\documentclass[sigconf,nonacm]{acmart}

\usepackage{booktabs}
\usepackage{graphicx}
\usepackage[export]{adjustbox}
\usepackage{tabularx}
\usepackage{enumitem}
\usepackage{microtype}
\usepackage{url}
\usepackage{listings}
\usepackage{float}

\setlist[itemize]{leftmargin=1.3em, itemsep=1.5pt, topsep=3pt}
\setlist[enumerate]{leftmargin=1.4em, itemsep=1.5pt, topsep=3pt}

\renewcommand\footnotetextcopyrightpermission[1]{}
\begin{document}

\title{Verbind: A Universal Spatial Client and Consent-Gated Runtime for ECMA-430 NLIP Agents}

\author{Aadvait Hirde}
\affiliation{%
  \institution{Indiana University}
  \city{Bloomington}
  \state{Indiana}
  \country{USA}
}
\email{ahirde@iu.edu}

\author{Sagar Samtani}
\affiliation{%
  \institution{Indiana University}
  \city{Bloomington}
  \state{Indiana}
  \country{USA}
}
\email{ssamtani@iu.edu}

\begin{abstract}
The growing number of AI agents available for travel, finance, and other high-impact tasks has become a significant coordination concern. Users often copy and forward the results of these agents across separate applications to complete a task that crosses organizations. Proactively connecting agents in one client can encourage users to review what each agent receives. In this study, we adopted the Natural Language Interaction Protocol (NLIP, ECMA-430 to ECMA-434) to design a universal client for automatically connecting independent NLIP agents on a canvas, \textbf{Verbind}. Verbind accounts for the transport and format of each agent to connect independent agents and their results, and only sends the fields approved by the user. Following principles of the NLIP standards, we rigorously evaluated Verbind with protocol unit tests, an end-to-end interoperability suite, and latency benchmarks. The results indicated that Verbind operates with the official \texttt{nlip\_server} without modification to its code. We demonstrated the practical utility through a use case by connecting nine vendor agents from a flight disruption.
\end{abstract}

\begin{CCSXML}
<ccs2012>
 <concept>
  <concept_id>10003120.10003121.10003129</concept_id>
  <concept_desc>Human-centered computing~Interactive systems and tools</concept_desc>
  <concept_significance>500</concept_significance>
 </concept>
 <concept>
  <concept_id>10002978.10003022.10003026</concept_id>
  <concept_desc>Security and privacy~Web application security</concept_desc>
  <concept_significance>300</concept_significance>
 </concept>
 <concept>
  <concept_id>10003033.10003039.10003048</concept_id>
  <concept_desc>Networks~Application layer protocols</concept_desc>
  <concept_significance>300</concept_significance>
 </concept>
</ccs2012>
\end{CCSXML}

\ccsdesc[500]{Human-centered computing~Interactive systems and tools}
\ccsdesc[300]{Security and privacy~Web application security}
\ccsdesc[300]{Networks~Application layer protocols}

\keywords{NLIP, ECMA-430, Universal Agent Client, Spatial Canvas, Consent-Gated Routing, Multi-Agent Interoperability}

\maketitle

% =============================================================================
\section{Introduction and Problem Definition}
\label{sec:intro}

AI vendors and standards bodies, such as Ecma International, have invested considerable effort in developing AI agents and agent protocols to support travel, finance, and other high-impact applications. Users typically interact with each agent through a chat application that is provided by the vendor of the agent. Users often rely on various agents and disparate applications to complete a task that crosses organizations, including airline, insurer, hotel, transit, and expense applications, to recover from a flight disruption. Once an agent returns a result, users must manually copy the structured data, receipts, and attachments into the application of the next organization.

One notable effort to connect these agents is the \textbf{Natural Language Interaction Protocol (NLIP)}, maintained by Ecma TC56, which standardizes agent communication using five standards: ECMA-430 (message format)~\cite{ecma430}, ECMA-431 (HTTP)~\cite{ecma431}, ECMA-432 (WebSocket)~\cite{ecma432}, ECMA-433 (AMQP 1.0)~\cite{ecma433}, and ECMA-434 (security profiles)~\cite{ecma434,xing2026nlip}. NLIP agents vary by transport (e.g., HTTPS, WebSocket, AMQP 1.0) and exchange text, JSON, binary files, GPS locations, conversation tokens, and generic extensions in a common message format~\cite{aiyagari2025security}. NLIP messages are also supported by reference packages beyond the standards, including \texttt{nlip\_sdk} and \texttt{nlip\_server}~\cite{nlip_sdk,nlip_server}. Once an organization publishes an NLIP endpoint, any compliant client can exchange messages with its agent. Users will then review the results of each agent and decide which results are forwarded to other agents.

Despite the strengths of NLIP and supporting packages from Ecma TC56, the procedure for coordinating agents has several key limitations. First, while the ECMA-431, ECMA-432, and ECMA-433 bindings are widely available to connect agents, there is no uniform transport or payload across agents~\cite{ecma431,ecma432,ecma433}. Different organizations may decide independently which transport and formats they will support, and adopting a single binding is not mandatory. This leads to a fragmented agent landscape in which users must operate multiple clients to complete a single task. Second, agents rely on structured receipts to return their results, which are often comprised of personal fields, including names, bookings, and payment details. As a result, users can forward both the fields that the next agent requires and fields that it does not require, where forwarded fields may not be reviewed. Third, chat applications show the results of each agent in a single thread. This technique is limited as a task often contains multiple agents of various types (e.g., airline, insurer, hotel) that respond at the same time. Fourth, existing enterprise services often rely on REST and do not provide an NLIP endpoint.

The limitations highlighted above clearly indicate the need for a universal client for the different transports, formats, and personal fields of NLIP agents. To achieve this objective, we adopted the NLIP standards to develop Verbind, an open-source universal client with a novel canvas. We contribute a novel system artifact that draws upon NLIP (ECMA-430)~\cite{ecma430}, React Flow~\cite{reactflow}, and the official \texttt{nlip\_sdk}~\cite{nlip_sdk}. Verbind has three novel components in its design:

\begin{itemize}
  \item A canvas that accounts for the transport and format of each agent to connect independent agents and their results.
  \item A consent dialog that shows the fields of each transfer and only sends the fields approved by the user.
  \item An Endpoint Studio that incorporates REST services and hosted models into the canvas as NLIP endpoints.
\end{itemize}

Each element of our proposed design was guided by the key limitations of chat applications in the context of coordinating NLIP agents. Following principles of the NLIP standards, we rigorously evaluated our proposed Verbind with protocol unit tests, an end-to-end interoperability suite, and latency benchmarks. We demonstrated the practical utility through a use case by connecting nine vendor agents from a flight disruption with an agent built on the official \texttt{nlip\_server} to recover the trip of a traveler.

\begin{figure*}[t]
  \centering
  \includegraphics[width=\textwidth]{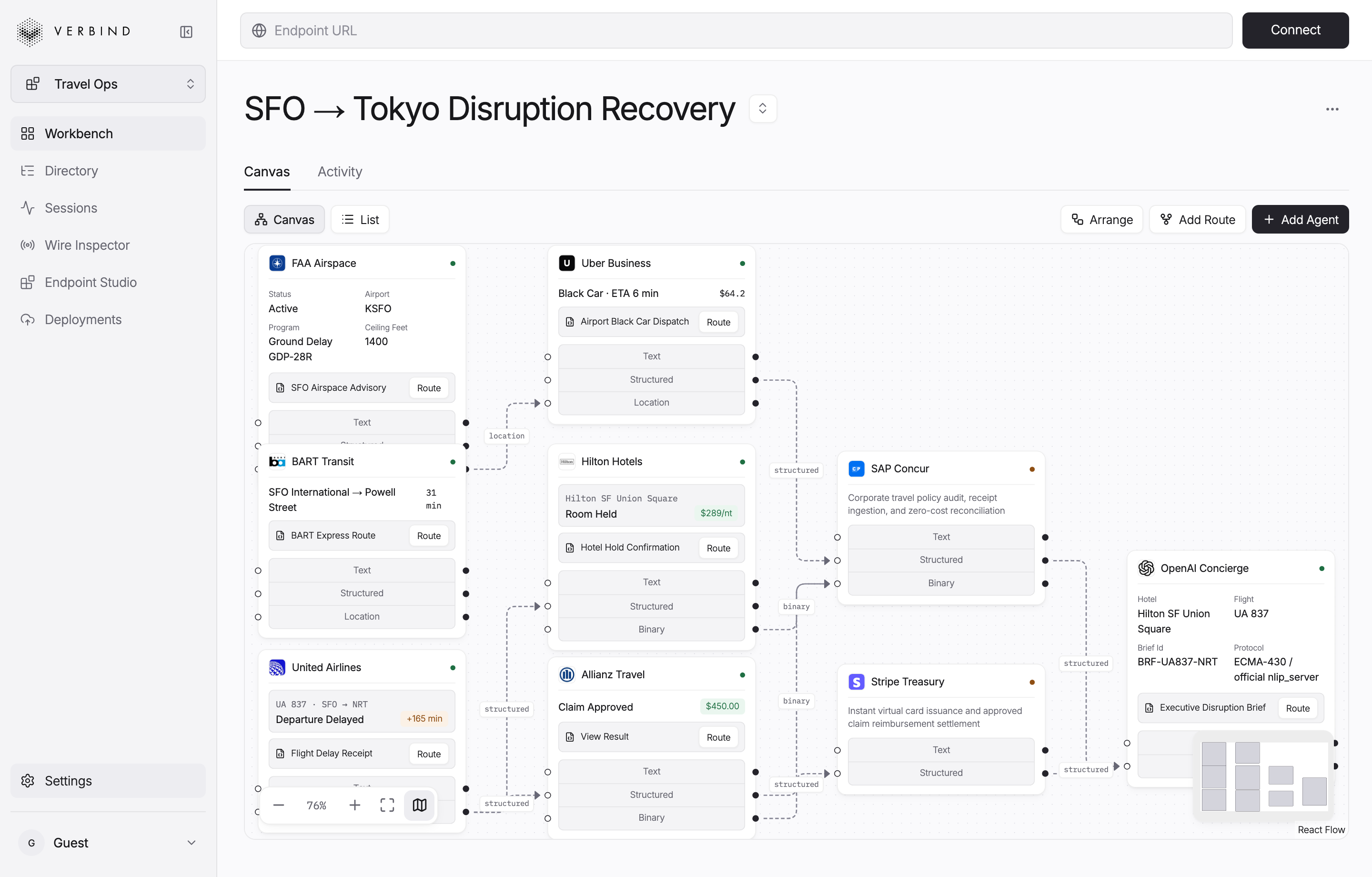}
  \caption{The Verbind Workbench with Nine Connected Agents for the Flight Disruption Use Case}
  \Description{Screenshot of the Verbind workbench showing nine agent cards arranged left to right on a canvas, connected by typed wires between format ports.}
  \label{fig:canvas}
\end{figure*}

% =============================================================================
\section{System Architecture and Security}
\label{sec:arch}

To address these limitations, we designed Verbind with two major components: (1) a control plane and (2) an execution plane. Both components can support multiple workspaces across a broad category of NLIP agents. The control plane is a web application that users sign in to and use to manage their workspaces, sessions, and consent rules. The execution plane is a separate service that connects to remote agents on behalf of the user. For both components, we designed custom programs to automatically queue the jobs and store the files that are returned when agents respond. We provide the frameworks and packages of each component in Table~\ref{tab:components}.

NLIP, maintained by Ecma TC56, is a protocol that defines a common message for agents~\cite{ecma430}. Each NLIP message provides a breadth of content, including text, JSON, files, and locations (if available). NLIP messages also include related information such as conversation tokens and nested messages. We developed a custom module to send and receive NLIP messages over HTTPS, WebSocket, and AMQP 1.0. Compared to chat applications, Verbind leverages a unique combination of the three NLIP transports designed to reach both web and queue-based agents.

\begin{table*}[t]
\centering
\caption{Summary of the Verbind Components, Transports, and Implementations}
\label{tab:components}
\scriptsize
\begin{tabularx}{\textwidth}{@{}>{\raggedright\arraybackslash}p{0.16\textwidth}>{\raggedright\arraybackslash}p{0.40\textwidth}>{\raggedright\arraybackslash}X@{}}
\toprule
\textbf{Category} & \textbf{Implementation} & \textbf{Role} \\
\midrule
Control plane & Next.js App Router, Drizzle, Better Auth, Stalwart SMTP (magic links), OAuth (Google, GitHub, Microsoft, Apple) & Sign-in, workspace isolation, consent rules, snapshots and wire traces (\texttt{/api/v1/workspace}) \\
Execution plane & \texttt{verbind-runtime}, \texttt{pg-boss}, PostgreSQL, S3 or local storage, \texttt{nlip-sdk==0.1.3} in a Python subprocess~\cite{nlip_sdk} & Outbound NLIP connections, Studio webhooks, LLM calls, published endpoints (\texttt{/e/<slug>/nlip}, bearer token) \\
ECMA-431 HTTPS~\cite{ecma431} & JSON POST with an 8\,MiB wire limit, Python HTTP peers (\path{fixtures/travel.py}) & United, FAA, Hilton, Uber, Stripe, SAP Concur \\
ECMA-432 WebSocket~\cite{ecma432} & Pooled connections, CBOR and JSON frames & \emph{BART Transit} \\
ECMA-433 AMQP 1.0~\cite{ecma433} & \texttt{rhea} and RabbitMQ 4.1 (\texttt{-{}-profile amqp}), \texttt{message/x-amqp-list} or JSON, correlation ID, reply queue & Brokered queue binding \\
Official \texttt{nlip\_server}~\cite{nlip_server} & \texttt{nlip-server} 0.1.3, FastAPI, \texttt{nlip\_sdk} (\path{agents/nlip-concierge/}) & \emph{OpenAI Concierge} at \path{runtime.verbnd.com/concierge/nlip/} \\
Studio REST Gateway & JSONPath adapter (\path{runtime/server.ts}) & \emph{Allianz Travel} over a \texttt{/claims} webhook with a PDF attachment \\
Local LLMs & \texttt{llama.cpp} (\texttt{SmolLM2}, \texttt{Qwen2.5}) & Model swap behind one published endpoint \\
\bottomrule
\end{tabularx}
\end{table*}

The responses of remote agents can contain malformed messages, injected prompts, or copied secrets and inadvertently expose a client to attacks from malicious endpoints. To mitigate these risks, we designed five security invariants that involve checking addresses, encrypting stored tokens, and removing secrets from traces. Once a job is sent, it is typically marked with a unique identifier and requires a response to complete the job. Verbind does not retry a job when the connection drops, as the action of the vendor (e.g., a booking) may be repeated.

% =============================================================================
\section{Verbind Workspaces}
\label{sec:ux}

The workbench, shown in Figure~\ref{fig:canvas}, is a canvas that places every connected agent in one workspace. Each agent card provides a breadth of information, including the status of the agent, its latest result, and a port for each message format (if available). For each pair of agents, we designed wires to automatically forward the results that are returned when an agent responds. Wires are only accepted between ports of the same format. We developed the workbench with React Flow~\cite{reactflow} and Dagre~\cite{dagre}, which arrange the agents from left to right, and adopted interaction patterns from n8n~\cite{n8n}.

\begin{figure}[t]
  \centering
  \adjincludegraphics[trim={0 {0.45\height} 0 0}, clip, width=\columnwidth]{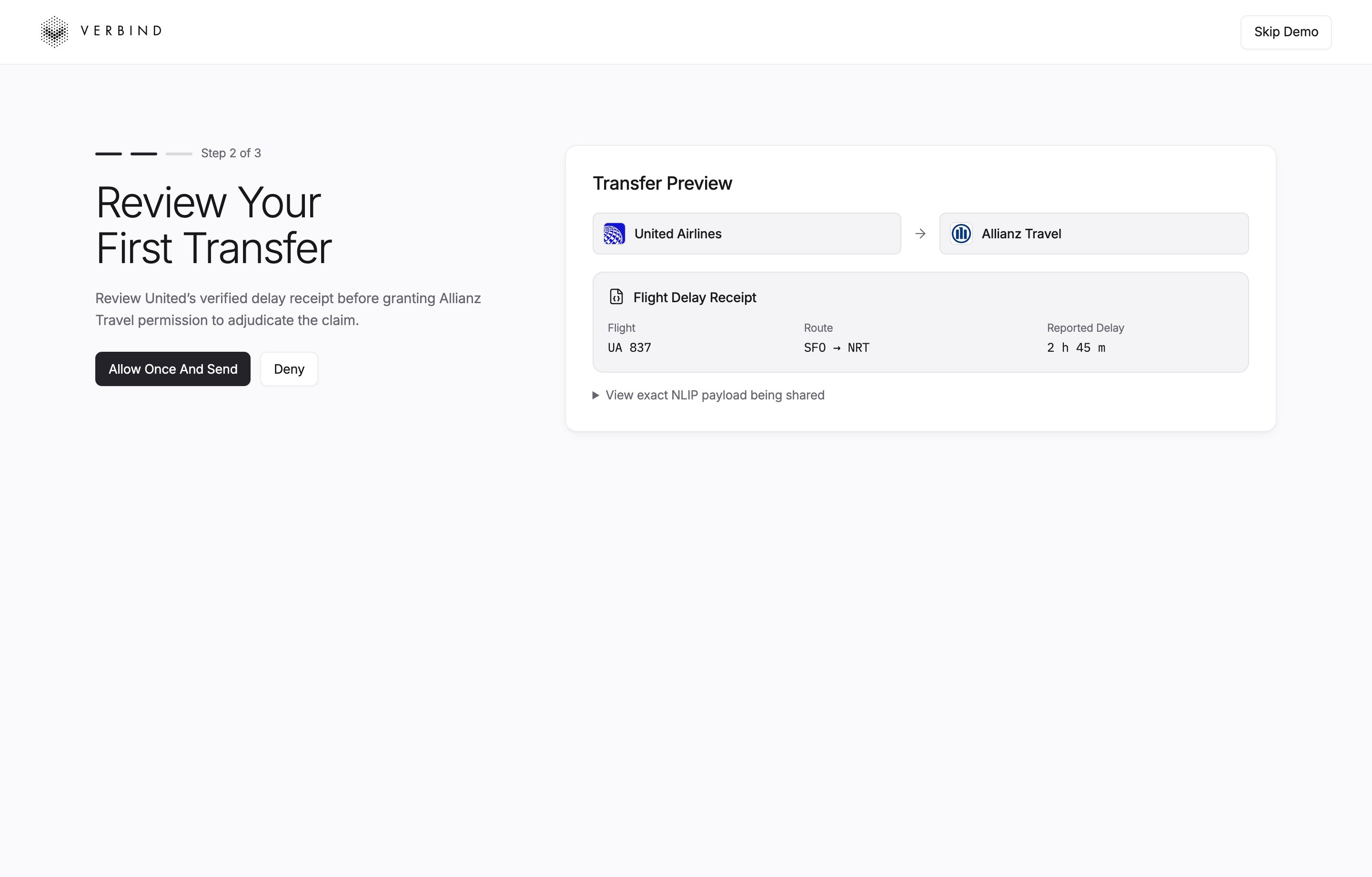}
  \caption{Transfer Consent Dialog for the Delay Receipt from United Airlines to Allianz Travel}
  \Description{Screenshot of a transfer preview dialog listing the delay receipt fields to be sent from United Airlines to Allianz Travel, with Allow Once And Send and Deny buttons.}
  \label{fig:consent}
\end{figure}

Users will then review and approve each transfer between agents based on the fields that the next agent will receive (Figure~\ref{fig:consent}). As shown in Figure~\ref{fig:consent}, the delay receipt from United Airlines is the only result that is sent to Allianz Travel, and the user can select \emph{Allow Once And Send} or \emph{Deny}. Once a transfer is approved, Verbind checks a SHA-256 digest of the message and sends it only when the digest is unchanged. Users may decide independently which rules apply to their identity, location, and files (\texttt{ask}, \texttt{allow}, or \texttt{deny}), and approving every transfer is not mandatory.

\begin{figure}[t]
  \centering
  \includegraphics[width=\columnwidth]{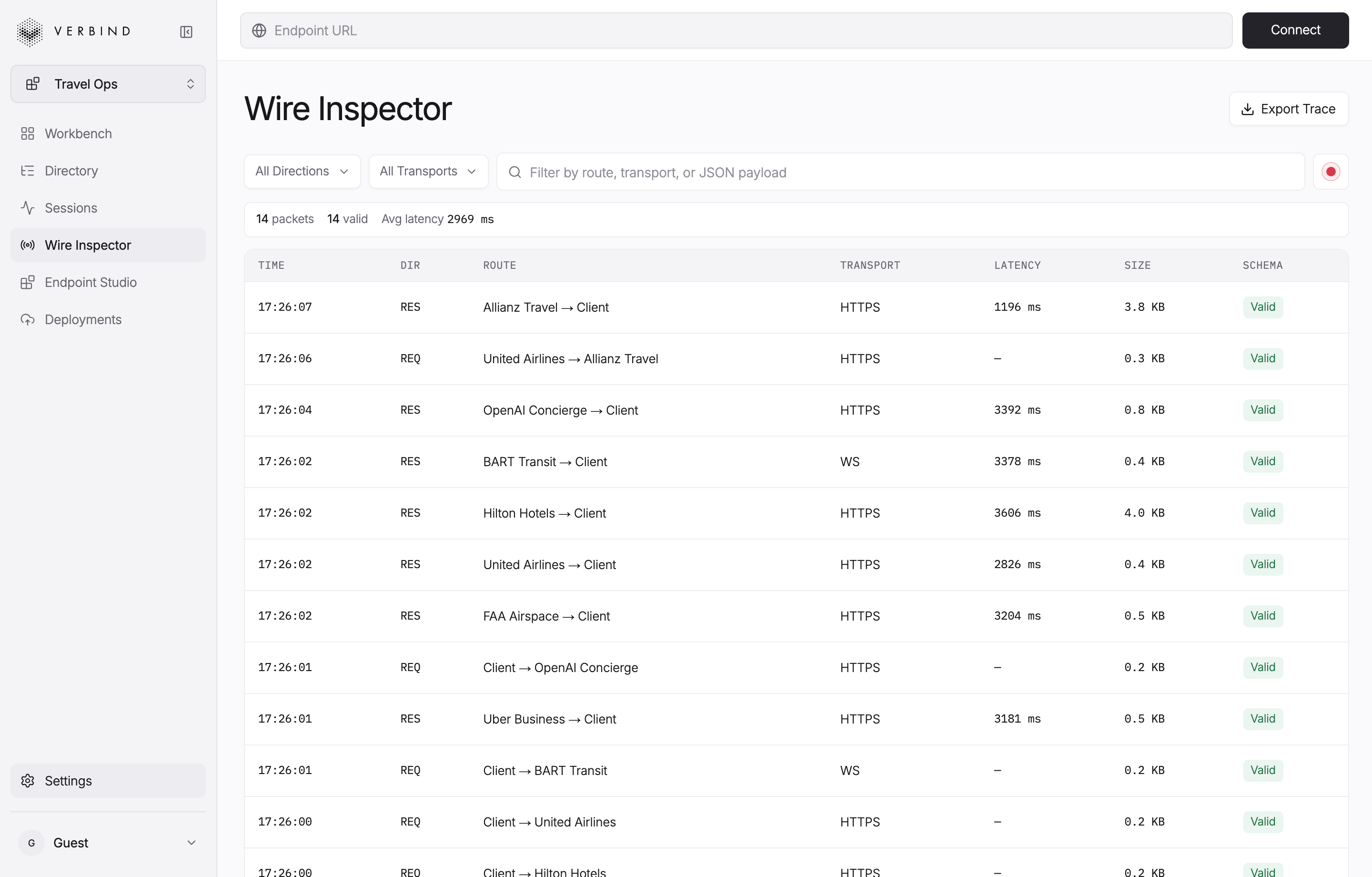}
  \caption{Wire Inspector with 14 Valid NLIP Packets from the HTTPS and WebSocket Transports}
  \Description{Screenshot of the Wire Inspector table listing captured packets with columns for time, direction, route, transport, latency, size, and schema validity.}
  \label{fig:wire}
\end{figure}

We also collected every request and response of a session in the Wire Inspector (Figure~\ref{fig:wire}). In total, the session in Figure~\ref{fig:wire} contains 14 packets from the HTTPS and WebSocket transports. Each packet provides a breadth of data, including direction, route, transport, latency, size, and schema validity. All 14 packets were valid NLIP messages, and the packets from the official \texttt{nlip\_server} and the Allianz decision are included. The Directory lists each discovered agent with its formats and transports (if available).

\begin{figure}[t]
  \centering
  \includegraphics[width=\columnwidth]{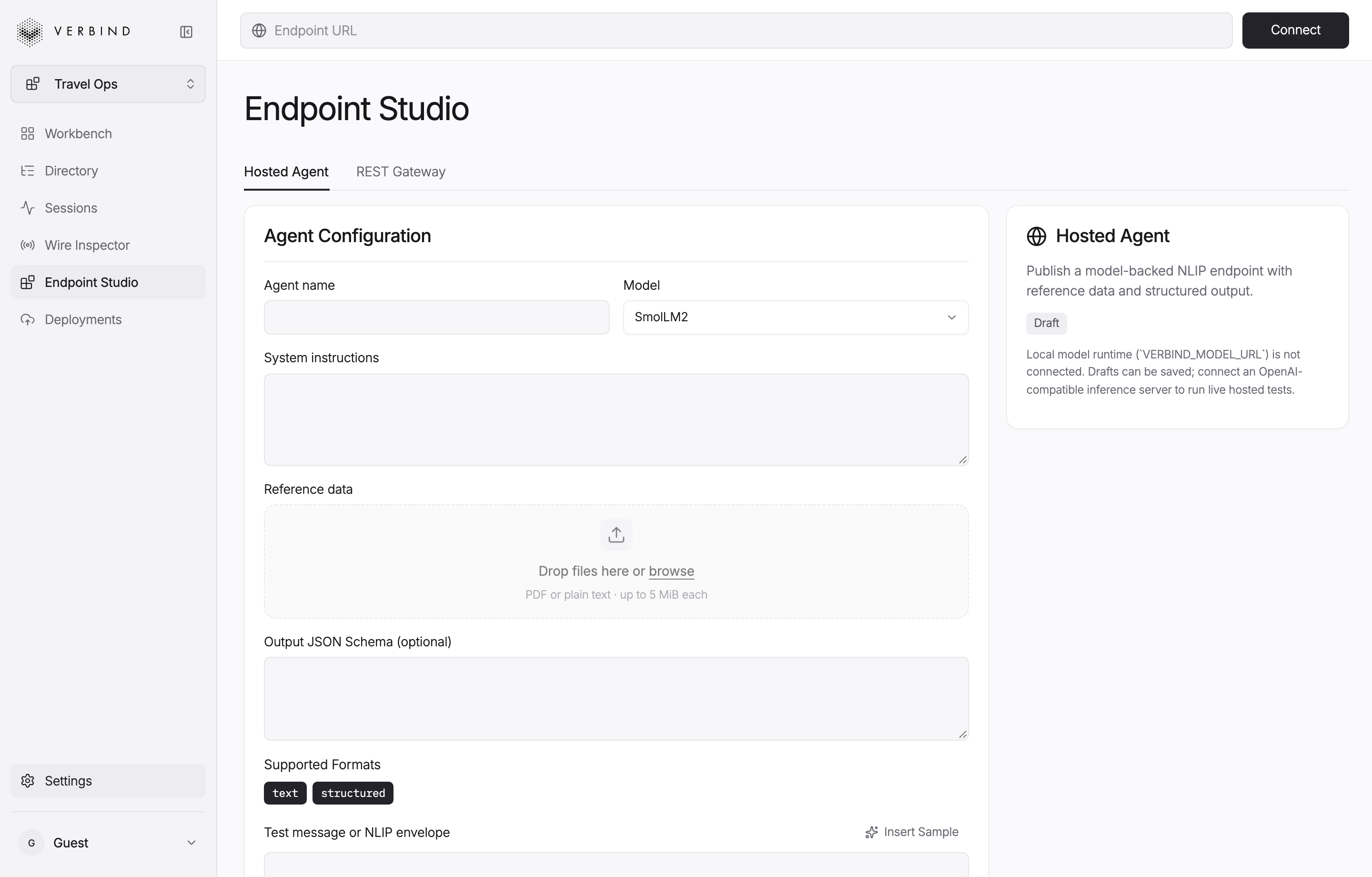}
  \caption{Endpoint Studio for Publishing REST Services and Hosted Agents as NLIP Endpoints}
  \Description{Screenshot of the Endpoint Studio form for configuring a hosted agent, with fields for name, model, instructions, reference documents, and output JSON Schema.}
  \label{fig:studio}
\end{figure}

Organizations occasionally offer REST services for their existing systems (e.g., insurance reimbursements). However, they are often not NLIP endpoints and cannot be reached by NLIP agents. For these services, we designed Endpoint Studio to automatically map the requests and responses of a REST service to NLIP messages (Figure~\ref{fig:studio}). We also developed a hosted agent in Endpoint Studio that answers from instructions, uploaded documents, and a selected model. An endpoint is only published after it passes a live test, and each published endpoint is protected by a token that the user can revoke.

% =============================================================================
\section{Use Case and Interoperability}
\label{sec:ecosystem}

To demonstrate the proof-of-concept and potential practical value of our proposed Verbind, we conducted a use case on a flight disruption. In this use case, a traveler (Maya Chen) is booked on United Airlines flight \texttt{UA 837} from SFO to Tokyo, which is delayed by 165 minutes due to a mechanical inspection. Travelers in this situation would otherwise visit nine vendor portals. We conducted the use case in three stages with nine agents in one workspace: (1) detecting the disruption, (2) recovering the trip, and (3) settling the costs.

We connected nine agents from three stages of the use case (additional details provided in Table~\ref{tab:ecosystem}). In the first stage, United Airlines, FAA Airspace, and BART Transit returned a delay receipt, a ground delay at SFO with terminal coordinates, and express rail routes, respectively. United Airlines is an HTTPS agent that returns the delay receipt of the flight. BART Transit is a WebSocket agent that streams rail routes to the workspace. For both agents, the results are returned to the same workspace.

In the second stage, Allianz Travel, Hilton Hotels, and Uber Business returned a reimbursement decision, a room, and a car, respectively. Allianz Travel is an agent that we published from Endpoint Studio over an existing reimbursement service. In the third stage, Stripe Treasury and SAP Concur returned a virtual card and an expense report, respectively. OpenAI Concierge is an agent that we built on the official \texttt{nlip\_server} to summarize the results of the other eight agents. For all nine agents, we provide the stage and the returned result in Table~\ref{tab:ecosystem}.

\begin{table}[t]
\centering
\caption{Summary of the Nine Agents in the Flight Disruption Use Case}
\label{tab:ecosystem}
\scriptsize
\setlength{\tabcolsep}{3pt}
\begin{tabularx}{\columnwidth}{@{}>{\raggedright\arraybackslash}p{0.15\columnwidth}>{\raggedright\arraybackslash}p{0.24\columnwidth}>{\raggedright\arraybackslash}X@{}}
\toprule
\textbf{Stage} & \textbf{Agent} & \textbf{Returned Result} \\
\midrule
1. Detect & United Airlines & Delay receipt for \texttt{UA 837} (165 minutes, SFO Gate~G9) \\
 & FAA Airspace & Ground delay (\texttt{GDP-28R}), terminal coordinates \\
 & BART Transit & Express rail routes, GPS pins \\
2. Recover & Allianz Travel & \$450 approved, signed PDF \\
 & Hilton Hotels & Union Square suite (\$289 per night), voucher PDF \\
 & Uber Business & Black Car to the FAA GPS pins \\
3. Settle & Stripe Treasury & Virtual card for the approved amount \\
 & SAP Concur & Receipts reconciled, net corporate cost of \$0 \\
 & OpenAI Concierge & Executive recovery brief \\
\bottomrule
\end{tabularx}
\end{table}

We integrated \texttt{nlip-server} 0.1.3 without modification, which resulted in two differences against ECMA-430~\cite{ecma430,nlip_server}. First, \texttt{nlip\_sdk} only accepts lowercase keys (e.g., \texttt{format}, \texttt{content}), and returned \texttt{HTTP 422} for messages with capitalized keys. Second, \texttt{nlip\_server} returns empty optional fields as \texttt{null}. We did not patch \texttt{nlip\_server}. Instead, Verbind sends the capitalized keys first, sends the lowercase keys once upon \texttt{HTTP 422}, and removes the \texttt{null} fields from the response. We also developed a unit test for this procedure and verified it against the deployed agent.

% =============================================================================
\section{Evaluation and Limitations}
\label{sec:eval}

We designed three technical experiments to evaluate Verbind: (1) protocol unit tests, (2) an end-to-end interoperability suite, and (3) latency benchmarks. In Experiment 1, we examine the correctness of the message formats, the blocking of private addresses, and the removal of secrets from traces with 11 unit tests. In Experiment 2, we evaluated the consent gate and Endpoint Studio across four categories: workspace isolation, consent, tokens, and transports. Experiment 3 presents the latency comparison of Verbind against direct HTTP calls to a Python NLIP agent with 20 simultaneous sessions.

All experiments were performed on a single Apple M5 Pro host with 48GB of random access memory (RAM) and an 18-core central processing unit (CPU). We present the p95 latency and frame time in Table~\ref{tab:bench}. Verbind passed all 11 unit tests and the end-to-end suite. Verbind achieved a p95 latency of 698.0\,ms from queue to dispatch, compared to the direct HTTP latency of 12.0\,ms and our target of 1,000\,ms. On a canvas with 100 agents, Verbind also achieved a p95 frame time of 16.8\,ms, compared to our target of 32.0\,ms.

\begin{table}[t]
\centering
\caption{Results of the Three Experiments}
\label{tab:bench}
\scriptsize
\setlength{\tabcolsep}{3pt}
\begin{tabularx}{\columnwidth}{@{}>{\raggedright\arraybackslash}X>{\raggedright\arraybackslash}p{0.21\columnwidth}>{\raggedright\arraybackslash}p{0.27\columnwidth}@{}}
\toprule
\textbf{Experiment} & \textbf{Command} & \textbf{Result} \\
\midrule
1. Protocol unit tests (11 tests) & \texttt{pnpm test} & Passed \\
2. End-to-end interoperability suite & \texttt{pnpm smoke} & Passed \\
3. Direct HTTP to Python NLIP peer & \texttt{pnpm bench} & 12.0\,ms (baseline) \\
3. Workbench queue-to-dispatch (20 concurrent sessions) & \texttt{pnpm bench} & 698.0\,ms (target $<$1,000\,ms) \\
3. Workspace provisioning to first result (20 sessions) & \texttt{pnpm bench} & 948.0\,ms \\
3. Canvas drag at 100 nodes (240 frames, $1440\times960$) & \path{scripts/canvas-benchmark.mjs} & 16.8\,ms (target $<$32.0\,ms) \\
Live capture on \texttt{verbnd.com} (14 packets) & Wire Inspector & 100\% valid (HTTPS, WebSocket) \\
\bottomrule
\end{tabularx}
\end{table}

Despite the strengths of Verbind and supporting results from our experiments, this research has several key limitations. First, while latency is widely used to evaluate a client, there is no measurement across regions in our benchmarks. All 20 sessions were launched on a single host, and our deployed client has recorded 1 to 3\,s of additional latency when its components are placed in different regions (Figure~\ref{fig:wire}). Second, the canvas has not been evaluated with users. We planned a usability study with 6 to 8 participants. However, it is not complete. Third, there is no global registry of NLIP agents. As a result, agents can only be discovered by their URL, a directory import, or Endpoint Studio. Finally, messages are only encrypted in transit (TLS) and not from end to end, which is defined in ECMA-434~\cite{ecma434}.

% =============================================================================
\section{Conclusion}
\label{sec:conclusion}

Completing a task across organizations requires users to interpret the results returned from each agent and forward them to the next agent, often through separate chat applications. Users struggle to coordinate these agents due to the number of applications and the inconsistency of transports and message formats. As a result, results that are copied by hand can inadvertently expose users to errors and to the loss of sensitive fields. In this research, we developed a novel universal client, Verbind, to automatically connect independent NLIP agents on a canvas.

We systematically evaluated Verbind through a series of experiments with protocol unit tests, an interoperability suite, and latency benchmarks. The results indicated that Verbind operates with the official \texttt{nlip\_server} without modification to its code. In addition, queuing each job and collecting the approval of the user keeps the latency of Verbind within our targets. We illustrated the potential practical value of Verbind through a use case connecting nine vendor agents from a flight disruption. There are two promising directions for future research. First, the Verbind design could be expanded to encrypt messages from end to end under ECMA-434 as agents are connected across untrusted proxies. Second, the planned usability study could be conducted to compare Verbind against a manual baseline. Both research directions can benefit multi-agent coordination in travel, finance, and other high-impact applications.

\begin{acks}
This work was based on work supported by the National Science Foundation (NSF) grant TIP-2533181 (Safe-OSE).
\end{acks}

\bibliographystyle{ACM-Reference-Format}
\bibliography{references_v5,references_ss}

% =============================================================================
\appendix
\section{Reproducibility and Additional Details}
\label{app:repro}

We collected all code, container definitions, and benchmarks of Verbind in one GitHub repository (release \texttt{v1.0.0}, MIT License)~\cite{verbind_repo}. Both the hosted client (\url{https://verbnd.com}) and the agent that we built on the official \texttt{nlip\_server} (\url{https://runtime.verbnd.com/concierge/nlip/}) can be reached by reviewers. We also collected the 667 npm, PyPI, and container components of Verbind in a software bill-of-materials (\texttt{sbom.cdx.json})~\cite{cyclonedx15}. For each experiment, we designed custom commands to automatically reproduce the results that are returned in Table~\ref{tab:bench}.

\begin{figure}[H]
  \centering
  \includegraphics[width=\columnwidth]{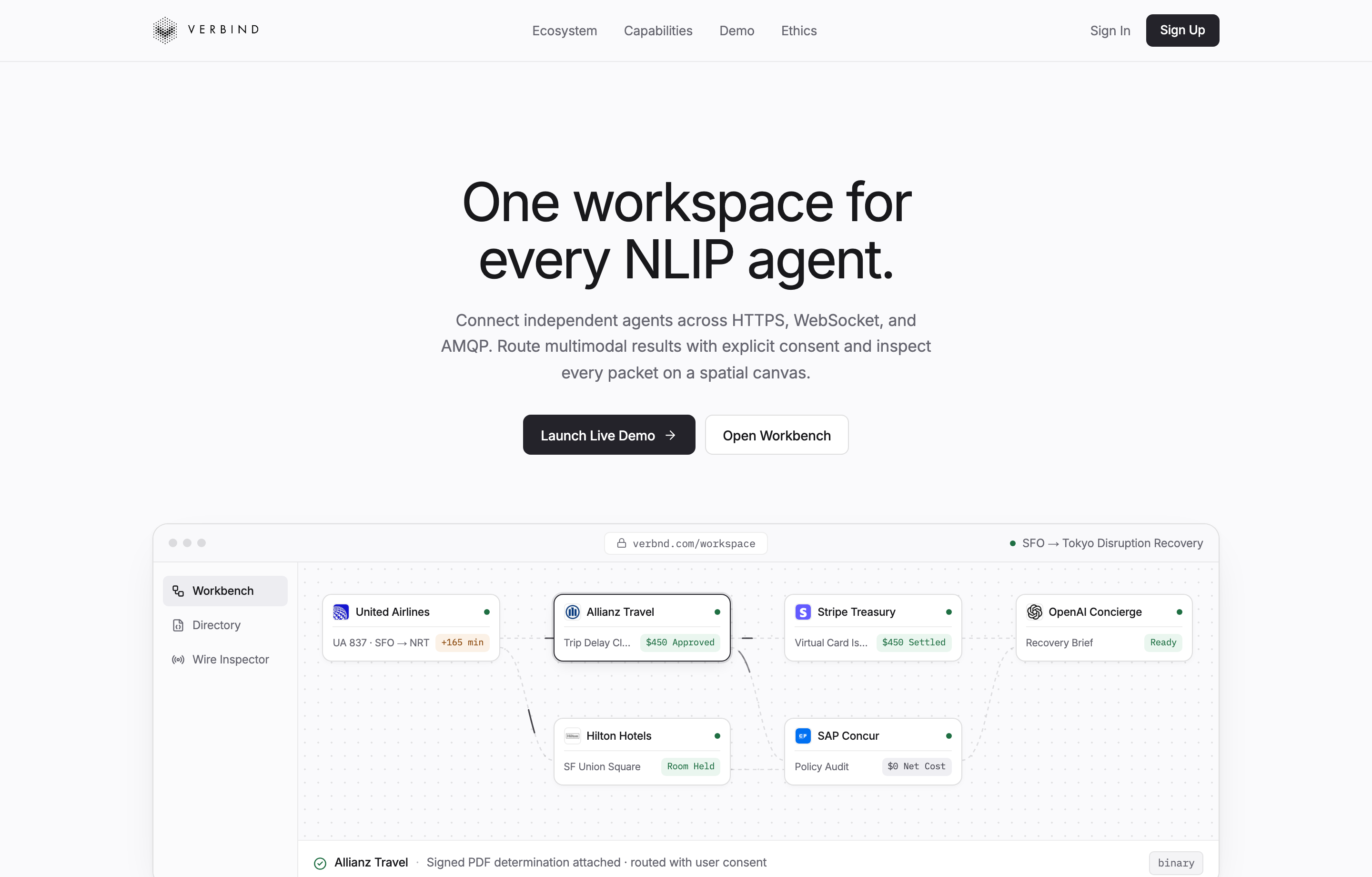}
  \caption{Landing Page of the Hosted Verbind Client (\url{https://verbnd.com})}
  \Description{Screenshot of the Verbind landing page above a live canvas preview.}
  \label{fig:landing}
\end{figure}

\begin{figure}[H]
  \centering
  \includegraphics[width=\columnwidth]{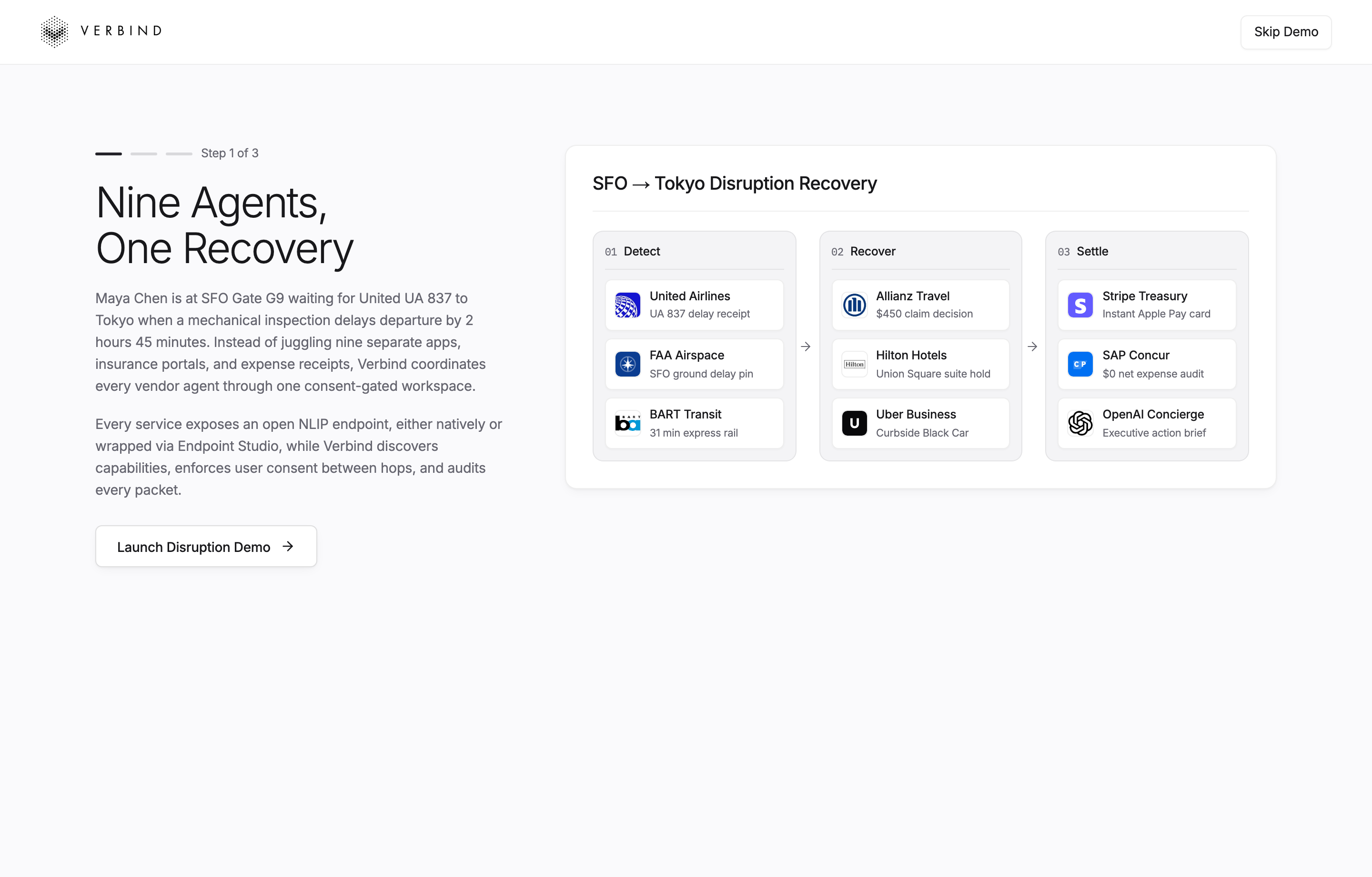}
  \caption{First Step of the Guided Flight Disruption Demonstration (\url{https://verbnd.com/demo})}
  \Description{Screenshot of the demo entry page grouping nine agents into Detect, Recover, and Settle columns with a Launch Disruption Demo button.}
  \label{fig:demo_step1}
\end{figure}

\end{document}